\pdfoutput=1
\documentclass[11pt,a4paper]{article}

\usepackage[margin=2.2cm]{geometry}
\usepackage[T1]{fontenc}
\usepackage[utf8]{inputenc}
\usepackage{lmodern}
\usepackage{microtype}
\usepackage{amsmath,amssymb}
\usepackage{booktabs}
\usepackage{placeins}
\usepackage{graphicx}
\graphicspath{{./}{../}}
\usepackage{xcolor}
\usepackage[numbers,sort&compress]{natbib}
\usepackage[colorlinks=true,linkcolor=blue!60!black,citecolor=blue!60!black,urlcolor=blue!60!black,pdfauthor={Daichi Watanabe},pdftitle={Profiling Batch-1 Serving for a Frozen 552B Sparse MoE: Bandwidth Walls, Limits of Linear Reconstruction, and Geometry-Aware Approximations}]{hyperref}

\title{\textbf{Profiling Batch-1 Serving for a Frozen 552B Sparse MoE:\\
Bandwidth Walls, Limits of Linear Reconstruction,\\
and Geometry-Aware Approximations}}

\author{\textbf{Daichi Watanabe}\\
Independent Researcher\\
X: \texttt{@chitatap\_lab} \quad GitHub: \url{https://github.com/i-Qbu/singul}}

\date{December 27, 2026 \quad {\small (Version 2.0; initial v1 release: December 14, 2026)}}

\begin{document}
\maketitle

\begin{abstract}
What physically governs single-conversation, batch-size-1 serving of a 552B-parameter sparse Mixture-of-Experts (MoE) language model under strict tail-throughput guarantees, where do zero-read linear or subgraph shortcuts fail without retraining, and what boundaries separate viable geometric approximations from exact full-model parity? Aggregate throughput benchmarks over large request batches obscure the bottlenecks that dominate interactive single-user inference, where responsiveness is set by the slowest 5\% of one-second commit windows (p05) on cold prompt inputs with zero hidden reasoning tokens. Using a commodity dual-socket DDR4 dynamic random-access memory (DRAM) host (48 cores, 448\,GiB RAM, 145.5\,GB/s measured dual-socket aggregate bandwidth) paired with two NVIDIA Tesla P40 GPUs (48\,GB video RAM [VRAM] total, error-correcting code [ECC] enabled) and 1\,GbE Transmission Control Protocol (TCP) external-table server, we conduct a pre-registered, zero-external-compute falsification campaign with suite-specific bit-exactness checks, alternating baseline--candidate--candidate--baseline (ABBA) timing on interleaved suites, and 13-gram-deduplicated corpus splits where applicable.
Three empirical conclusions emerge. First, once external-table fetch latency is reduced from 129.7 to 0.685\,ms/token via 16-thread batched TCP (lifting p05 decode throughput from 3.95 to 11.49\,tok/s with 0\,bit-diff across 9 comparisons), exact batch-1 MoE serving is constrained by host memory traffic: even under 100\%-accepted oracle 8-token speculative verification (64 rounds per domain, timed in single-pass W1$\to$W4$\to$W8 order), mean round latencies are 354.4\,ms on Japanese (7.225\,GB/step mean node-1 integrated memory controller [IMC] read, 20.39\,GB/s round-average ratio) and 435.7\,ms on code (13.275\,GB/step, 30.47\,GB/s; conditional read-time estimate 67.15 and 123.37\,ms if assuming a separately measured 107.6\,GB/s node-1 rate, with 110.6\,GB/s also observed on another day), reaching interpolated internal-clock 1-second p05 throughputs of 16.49 and 16.04\,tok/s in this implementation; 128-token catch-up prefill requires 10.07--10.29\,s (routed experts 5.58\,s, attention 4.04\,s). Parallelizing the indexer with $O(1)$ epoch membership yields a 14.5--16.3$\times$ indexer speedup at 0\,bit-diff, whereas enabling BF16 gate fusion regresses GPU wait by up to +54\% (+53\% on 128-token catch-up).
Second, tested zero-read shortcuts fail their pre-registered gates: in 128-dimensional ridge regressions ($128 \to 5120$, combining 96 compressed router dimensions or 96 compressed resident shared-expert dimensions with 32 common features while keeping the 552B backbone frozen), the squared-norm residual ratio $R = \sum \|y - \hat{y}\|_2^2 / \sum \|y\|_2^2$ stays between 0.8869 and 0.9662 across layers 20 and 32 (exceeding the $R \le 0.50$ gate in all cells), and standalone pruned causal circuits trail the stronger equal-read baseline by 1 point in each domain (7/12 vs.\ 8/12 contiguous and 5/12 random on Japanese; 9/12 vs.\ 10/12 and 10/12 on code) while flipping to 12/12 vs.\ 0/12 on this code two-choice task under same- vs.\ swapped-prompt layer-36 state injection.
Third, structured approximations show targeted gains alongside explicit stopping boundaries: restoring compressed long-range state reaches code full-vocabulary Kullback--Leibler (KL) divergence 0.0486 (125/128 top-1); a LogSumExp gradient surface ($\sqrt{d}\nabla F$) passes isolated layer-20 speed gates (28.2\% and 42.3\% of exact scan time) and cuts parallel layer-20 time in full-body replacement across 4 unseen documents by 15.1--28.5\% (512 fixed-sequence positions total, 256 per domain: top-1 agreement on 238 of 256 positions [92.97\%, $-6$ ground-truth hits] in Japanese and 254 of 256 [99.22\%, +1 hit] in code, for 492 of 512 [492/512] overall), but misses strict 100\% exact parity on both fixed positions (492/512) and 256-token free generation (matching 40 of 128 tokens in Japanese and 101 of 128 in code, for 141 of 256 [141/256] overall, with 0 repetitions or UTF-8 errors), triggering the provisional gate \texttt{NO\_GO\_QUALITY\_COLLAPSE} (\texttt{DOWNSTREAM\_TOP1\_CHANGE} and \texttt{FREEGEN\_DIVERGENCE}); and a 4-layer causal core with a single 128-strided head propagates 1,024-token-distant flips from position~0 of 1,025-token prompts across 16/16 pairs at 0.9625\,ms/token (p05 1,043\,tok/s, zero extra parameters). All code, raw logs, and negative results are released publicly.
\end{abstract}

\section{Introduction}
\label{sec:intro}

Sparse Mixture-of-Experts (MoE) language models deliver high predictive quality per floating-point operation (FLOP) by activating only a small fraction of parameters per token. When a 552B-parameter sparse MoE is served to a single interactive user at batch size~1 on memory-bandwidth-constrained hardware, however, wall-clock latency is governed not by arithmetic throughput, but by byte movement across host DRAM, PCIe, and GPU memory. In real-time single-conversation workloads, perceived responsiveness is determined not by mean throughput amortized across large request batches, nor by warm-cache continuations, but by the \emph{slowest 5\%} of one-second commit windows (p05 throughput) on cold prompt inputs with zero hidden reasoning tokens.

This distinction raises three foundational questions for single-stream MoE inference. First, once software and network I/O overheads are stripped away, what physical memory-traffic constraints limit exact batch-1 execution, multi-token speculative verification, and chunked catch-up prefill? Second, can routed expert weight reads be bypassed without retraining via compact linear ridge predictors from resident features or via standalone sparse causal subgraphs? Third, where unstructured shortcuts fail, how far do selective long-range state restoration, LogSumExp attention geometry, and single-head strided causal cores advance latency and fidelity---and precisely where do their own pre-registered gates stop?

Existing acceleration techniques---including speculative decoding, low-rank or linear expert surrogates, dynamic layer routing, and attention approximations---are predominantly evaluated on mean throughput over batched workloads or after multi-billion-token fine-tuning. To separate genuine structural signal from benchmark artifacts before committing training compute, we adopt a \emph{falsification-first} protocol on an unmodified, frozen 552B sparse MoE (40 layers, 384 routed experts with top-6 selection plus one resident shared expert per layer, 129,280 vocabulary, MXFP4 routed experts, and BF16/FP8 dense layers). Each experiment specifies a quantitative pass/fail gate up front and applies suite-specific bit-exact baseline checks, timing protocols (same-day ABBA interleaving where noted, and single-pass W1$\to$W4$\to$W8 ordering on oracle 8-token verification), and 13-gram overlap audits documented in Section~\ref{sec:protocol}.

Proceeding from system-level profiling to mechanism-level falsification and constructive probes, this paper establishes four results that initiate the Singul research series:
\begin{enumerate}
  \item \textbf{Exact Batch-1 Memory-Traffic Profile and Kernel Reuse Bottlenecks (Section~\ref{sec:bandwidth}):} Eliminating external-table file I/O via 16-thread batched TCP reduces fetch latency from 129.7 to 0.685\,ms/token (lifting p05 decode from 3.95 to 11.49\,tok/s at 0\,bit-diff), after which even 100\%-accepted 8-token oracle verification reaches only 16.49\,tok/s on Japanese (7.225\,GB/step mean node-1 IMC read over 354.43\,ms) and 16.04\,tok/s on code (13.275\,GB/step over 435.73\,ms). Decomposing 128-token catch-up prefill (10.07--10.29\,s) demonstrates a 14.5--16.3$\times$ bit-exact indexer speedup, uncovers a +54\% GPU-wait regression from BF16 gate fusion (+53\% on 128-token catch-up), and shows via 64/128-token chunk scaling that single-node non-uniform memory access (NUMA) placement and per-expert weight-panel reuse---rather than unique chunk-expert counts alone---govern CPU routed latency.
  \item \textbf{Systematic Falsification of Tested Zero-Read Surrogates (Section~\ref{sec:negative}):} In 128-dimensional ridge regressions ($128 \to 5120$) from resident shared-expert features (A026) or 96-dimensional compressed router logits plus 32 common features (A021), the squared-norm residual ratio $R$ remains 0.8869--0.9662 across layers 20 and 32, exceeding the $R \le 0.50$ pass gate in every cell. Single-layer second-order frozen-expert interventions shift only 0.20--0.72\% of target logit interactions, and late-step switching from window to compressed restoration fails at all 8 tested positions.
  \item \textbf{Standalone Circuit Failure vs.\ Layer-36 State Injection on Code Two-Choice Probes (Section~\ref{sec:negative}):} Standalone pruned causal circuits (60.9--66.9\% of full 40-layer read bytes) score 7/12 on Japanese (beating 5/12 equal-read random, but trailing 8/12 contiguous) and 9/12 on code (trailing 10/12 contiguous and 10/12 random), missing the stronger equal-read control by 1 point in each domain. On the code two-choice probe, injecting the full-body layer-36 input flips accuracy to 12/12 (same prompt) and 0/12 (swapped prompt), showing that upstream state alignment outweighs isolated subgraph sparsity on this task.
  \item \textbf{Geometry-Aware Probes, Honest Stopping Gates, and Strided Receptive Expansion (Section~\ref{sec:positive}):} Selective restoration of compressed long-range state reaches code full-vocabulary KL 0.0486 (125/128 top-1). Replacing layer-20 attention with a LogSumExp gradient surface ($\sqrt{d}\nabla F$, A012) passes isolated speed gates and cuts parallel layer-20 time in full-body replacement by 15.1--28.5\% (512 fixed positions across 4 documents: code top-1 254/256 = 99.22\%, +1 ground-truth hit; Japanese 238/256 = 92.97\%, $-6$ hits; 492/512 combined), while halting at the provisional strict full-parity gate across both fixed positions (492/512) and 256-token free generation (141/256 exact matches, \texttt{NO\_GO\_QUALITY\_COLLAPSE}: \texttt{DOWNSTREAM\_TOP1\_CHANGE} and \texttt{FREEGEN\_DIVERGENCE}). Finally, striding a single attention head by 128 tokens in a 4-layer causal core propagates position-0 flips across 1,024 tokens to the final position of 1,025-token prompts on 16/16 pairs at 0.9625\,ms/token (+0.25\% overhead, p05 1,043\,tok/s, zero extra parameters); observing 0/32 zero-shot retrieval hits in a 130-update smoke test---where 84\% of trainable parameters resided in the 129,280-token vocabulary head---subsequently motivated the compact write-decoupled recursive design of Paper~2~\citep{singul2refractloop2026}, while the non-zero tail and stopping limits of soft approximations motivated the variational framework of Paper~3~\citep{singul3staton2026}.
\end{enumerate}

\section{Experimental Protocol and Measurement Hygiene}
\label{sec:protocol}

Evaluating tail latency and frozen-backbone approximations on a 552B-parameter model requires measurement controls that prevent background contention, silent numerical drift, or corpus overlap from masquerading as algorithmic gains. Before examining individual latency bottlenecks or surrogate hypotheses, we summarize the hardware testbed and specify the exact scope of each verification check across Sections~\ref{sec:bandwidth}--\ref{sec:positive}.

All host measurements execute on a dual-socket Intel Xeon server (48 physical cores, 448\,GiB DDR4 DRAM, 145.5\,GB/s measured dual-socket aggregate memory bandwidth; separately measured NUMA node-1 bandwidth figures of 107.6\,GB/s and 110.6\,GB/s recorded across prior host checks) equipped with two NVIDIA Tesla P40 GPUs (\texttt{sm\_61}, 48\,GB GDDR5 VRAM total, ECC enabled) and a dedicated external-table service connected over 1\,GbE TCP.

\paragraph{Suite-Specific Integrity Gates, Timing Protocols, and Leakage Audits.}
Rather than assuming uniform equivalence, each benchmark suite enforces explicit, logged integrity gates matched to its execution path:
(i)~all instrumented 552B layer-probe binaries (A026/A021, IDEA-16, A012 body replacement, and A032) passed a three-way byte-identical check (unmodified baseline vs.\ hook-off vs.\ hook-on exact) across 8,791,040 bytes of full-vocabulary logits (\texttt{cmp -s}, 0\,bit-diff; plus 264,765,440 bytes across $4 \times 128 = 512$ fixed positions in A012);
(ii)~the 16-condition catch-up prefill suite verified bit-for-bit identity across 49,643,520 bytes of final-position logits (96 receipts) with zero major page faults, and batched TCP external-table serving matched baseline logits across 9 comparisons on 3 inputs;
(iii)~oracle 8-token speculative verification (W8) verified exact full-logit identity across W1/W4/W8 on a dedicated 128-step check (66,708,480 bytes, \texttt{cmp -s}) and then ran the 512-step timed sweep once per width in W1$\to$W4$\to$W8 order on each domain under an exclusive lock (start-of-run 1-minute load 0.62; continuous quietness across the entire sweep was not logged), verifying token IDs and fingerprints using internal-clock 1-second windows;
(iv)~comparative timing suites for batched TCP external-table I/O, 16-condition catch-up prefill, isolated and full-body A012, and Tesla~P40 Plan~B-1H executed under an exclusive host lock (pre-run 1-minute load average $<2.0$ on probe and P40 runs) using same-day ABBA arm interleaving; and
(v)~every experiment partitioning fit, tune, or evaluation corpora verified zero 13-gram token overlap, while custom evaluation harnesses (state save/restore, catch-up state, A026, A032, and Plan~B-1H) executed injected negative controls (such as bit flips, label swaps, index shifts, or missing fields) before recording metrics.

\section{The Memory-Bandwidth Wall in Exact Batch-1 Serving}
\label{sec:bandwidth}

Within the verification framework of Section~\ref{sec:protocol}, the first question is how far exact, approximation-free execution can be pushed on commodity hardware. In this section, we eliminate external-table file I/O, measure 8-token oracle speculative verification against host DRAM traffic, and decompose chunked catch-up prefill across layers and hardware subsystems.

\paragraph{Eliminating External-Table I/O Exposes Host Memory Traffic.}
External lookup latency is not the fundamental ceiling of exact batch-1 decode once row fetches are batched across threads. Replacing synchronous file-based external-table reads with 16-thread batched TCP reduced per-token row fetch latency from 129.7 to 0.685\,ms/token on a 512-token Japanese trace, lifting output p05 throughput from 3.95 to 11.49\,tok/s while preserving exact logit identity across all 9 comparisons (3 inputs). With external I/O compressed below 0.7\,ms/token, host DRAM and GPU weight movement dominate execution time.

\paragraph{Oracle Speculative Verification and Host DRAM Traffic.}
Perfect draft prediction cannot push batch-1 sparse MoE decode to 100\,tok/s in our implementation because distinct tokens in an 8-token window activate largely distinct routed experts. When an oracle supplies 100\%-accepted 8-token drafts (W8, 64 timed rounds = 512 tokens per domain executed in single-pass W1$\to$W4$\to$W8 order after a separate 128-step, 66,708,480-byte bit-exactness check), mean NUMA node-1 IMC read volume---which includes routed weights alongside other host memory reads---reaches 7.225\,GB/step on Japanese and 13.275\,GB/step on code. Mean round wall-clock times are 354.43\,ms (354.4\,ms rounded; total read divided by total time = 20.39\,GB/s) on Japanese and 435.73\,ms (435.7\,ms rounded; 30.47\,GB/s) on code. Round-level averages cannot establish momentary bandwidth saturation during read bursts; conditionally assuming a separately recorded 107.6\,GB/s node-1 rate (110.6\,GB/s was also recorded on another day) yields read-component estimates of $\approx$67.15\,ms (Japanese) and $\approx$123.37\,ms (code) per 8-token step, so only code exceeds the 80\,ms 8-token budget for 100\,tok/s (10\,ms/token) from that conditional read estimate alone. In this implementation, even under 100\% oracle acceptance, interpolated internal-clock 1-second rolling-window p05 throughput reaches 16.49\,tok/s on Japanese and 16.04\,tok/s on code, consistent with recent MoE speculative-budgeting analyses~\citep{moespec2026}.

\paragraph{Catch-Up Prefill Decomposition, Step-1 Pitfalls, and Step-2a Chunk Scaling.}
If continuous 552B execution is memory-bound, an alternative system design pairs a fast GPU-resident lightweight core for routine tokens with exact 552B catch-up prefill whenever uncertainty rises. To test the feasibility of this handoff, we profiled exact catch-up from both empty ($0+$) and 1,025-token strict parent ($1025+$) states, comparing 16-token chunked prefill computing final-position logits only (Arm~B) against token-by-token execution (Arm~A). Across all 16 conditions (96 receipts, 49,643,520\,B logits), Arm~B matched Arm~A bit-for-bit with zero major page faults.

\begin{table}[tbp]
\centering
\caption{Exact catch-up latency (p50, ms) on the frozen 552B MoE (Arm~B, final-position logits only) across the chunk-16 baseline (\texttt{031}), Step-1 indexer parallelization without BF16 gate fusion (\texttt{S1-c16}), and Step-2a chunk-width scaling (\texttt{S2a-c64}, \texttt{S2a-c128}). All 49,643,520\,B logits match bit-for-bit across all runs (identical SHA-256).}
\label{tab:catchup}
\small
\resizebox{\textwidth}{!}{%
\begin{tabular}{lrrrrrr}
\toprule
Condition (Domain) & 031 (c16) & S1-c16 & S2a-c64 & S2a-c128 & $\Delta_{\text{c128}}$ (ms) & Unique Exp (c16$\to$c128) \\
\midrule
ja 0+90 & 5,472.4 & 5,544.0 & 5,300.0 & \textbf{5,253.9} & $-$218.5 & 7,720 $\to$ 4,459 \\
ja 0+1025 & 70,230.7 & 68,652.5 & 66,253.1 & \textbf{65,754.4} & \textbf{$-$4,476.3} & 80,130 $\to$ 33,740 \\
ja 1025+1 & 184.4 & 185.4 & 223.5 & 192.0 & +7.6 & 240 $\to$ 240 \\
ja 1025+128 & 10,073.0 & 9,366.5 & 9,065.9 & \textbf{8,882.7} & \textbf{$-$1,190.3} & 10,006 $\to$ 4,119 \\
code 0+97 & 6,070.5 & 6,028.8 & 5,893.8 & \textbf{5,761.8} & $-$308.7 & 11,000 $\to$ 5,499 \\
code 0+1025 & 71,744.8 & 68,895.9 & 65,192.4 & \textbf{64,959.0} & \textbf{$-$6,785.8} & 109,305 $\to$ 36,592 \\
code 1025+1 & 185.8 & 186.1 & 189.8 & 191.9 & +6.0 & 240 $\to$ 240 \\
code 1025+128 & 10,293.7 & 9,358.3 & \textbf{8,842.0} & 8,877.3 & \textbf{$-$1,416.4} & 13,976 $\to$ 4,655 \\
\bottomrule
\end{tabular}%
}
\end{table}

\begin{figure}[tbp]
\centering
\includegraphics[width=\textwidth]{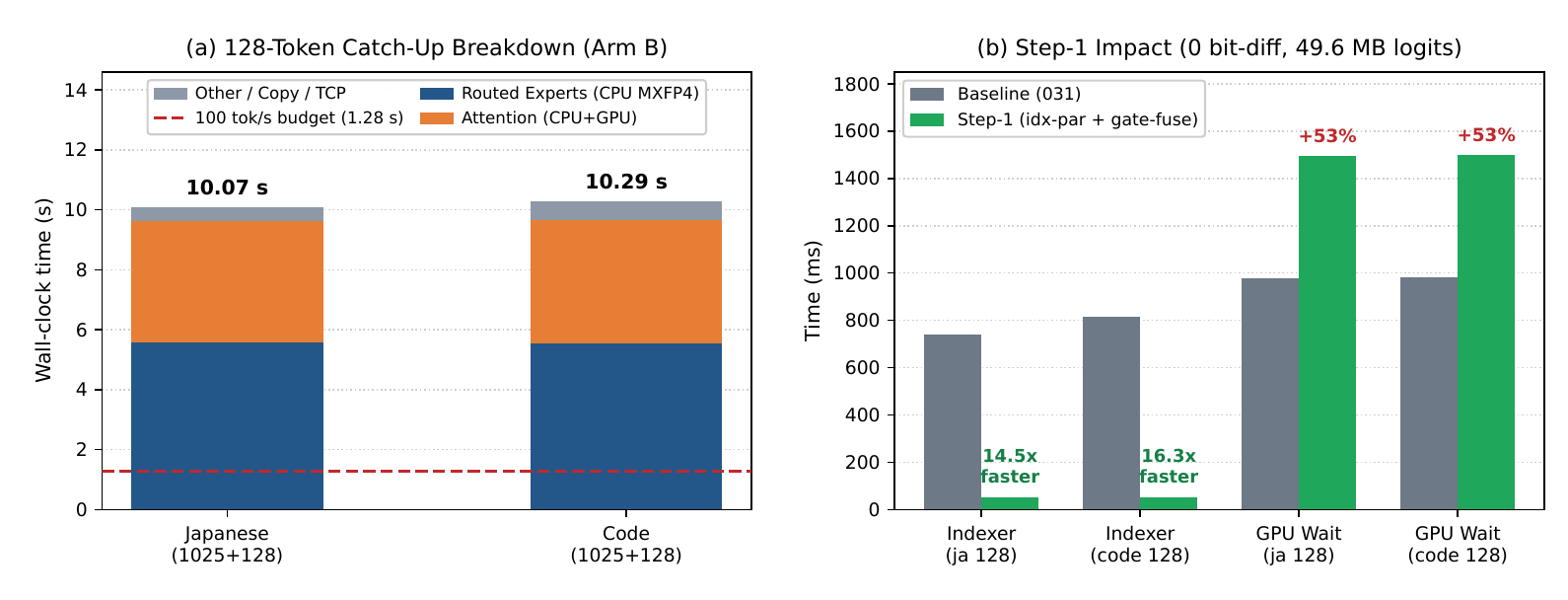}
\caption{Exact catch-up profiling and Step-1 kernel trade-offs on the frozen 552B MoE (Arm~B, 0\,bit-diff across 49.6\,MB of logits). (a)~128-token catch-up wall-clock breakdown ($1025+128$) into CPU MXFP4 routed experts, CPU+GPU attention, and other/copy/TCP overhead relative to the 100\,tok/s (1.28\,s) budget. (b)~Step-1 parallelized indexer with $O(1)$ epoch membership (14.5--16.3$\times$ speedup) contrasted against the GPU-wait regression (+53\% on the 128-token conditions; up to +54\% across the full suite) triggered when BF16 gate fusion is enabled simultaneously.}
\label{fig:step1}
\end{figure}

Table~\ref{tab:catchup} and Figure~\ref{fig:step1} isolate three concrete system-level findings:
\begin{itemize}
  \item \textbf{Both routed experts and attention exceed a 10\,ms/token catch-up budget:} On 128-token catch-up ($1025+128$), total wall-clock latency is 10.07\,s on Japanese and 10.29\,s on code against a 1.28\,s budget at 100\,tok/s (Figure~\ref{fig:step1}a). On Japanese, CPU MXFP4 routed experts consume 5.58\,s (213.4\,GB IMC reads across 10,006 unique chunk-experts) and attention consumes 4.04\,s. Hardware counter inspection revealed that GGUF weight pages resided predominantly on NUMA node~1 in 4\,KiB pages, realizing only $\sim$38\,GB/s effective bandwidth (26\% of the 145.5\,GB/s dual-socket ceiling).
  \item \textbf{Bit-exact indexer parallelization succeeds, whereas BF16 gate fusion contends with GPU wait:} Parallelizing token indexing with $O(1)$ epoch membership accelerated the indexer by 14.5--16.3$\times$ at exact 0\,bit-diff (Figure~\ref{fig:step1}b). Enabling BF16 shared-gate fusion alongside it, however, regressed GPU synchronization wait by +53\% on the 128-token catch-up runs (and up to +54\% across the suite); disabling gate fusion (\texttt{S1-c16} in Table~\ref{tab:catchup}) retained the indexer gain cleanly, trimming 128-token catch-up to 9,366.5\,ms (Japanese) and 9,358.3\,ms (code).
  \item \textbf{Chunk scaling isolates per-expert weight-panel reuse over unique activation counts:} Widening exact prefill chunks from 16 to 64 and 128 tokens (\texttt{S2a-c64}, \texttt{S2a-c128}) reduced end-to-end latency by \textbf{$-$1.19\,s} (Japanese 128, c128), \textbf{$-$1.45\,s} (code 128, c64; $-$1.42\,s at c128), \textbf{$-$4.48\,s} (Japanese 1,025), and \textbf{$-$6.79\,s} (code 1,025) at 0\,bit-diff. Notably, although unique chunk-expert activations dropped by \textbf{58.8--66.7\%} (code 128: $13,976 \to 4,655$; code 1,025: $109,305 \to 36,592$), CPU routed execution time remained nearly flat ($5.54 \to 5.52$\,s), demonstrating that inner-loop weight-panel reuse and single-node NUMA placement---not chunk-level expert deduplication alone---constitute the primary remaining host bottleneck.
\end{itemize}

\FloatBarrier
\section{Systematic Falsification of Zero-Read Surrogates}
\label{sec:negative}

Because exact batch-1 serving and catch-up are bounded by expert weight traffic in Section~\ref{sec:bandwidth}, a natural hypothesis is to skip reading routed expert weights altogether by predicting their combined output linearly from features already resident in memory, or by pruning the 40-layer model down to a small task-specific causal circuit. In this section, we test four surrogate families without retraining the 552B backbone against pre-registered gates and document the exact failure mode of each shortcut.

\paragraph{Limits of 128-Dimensional Zero-Read Ridge Reconstruction (A026 / A021).}
Tested 128-dimensional ridge predictors fitted on frozen 552B representations fail to reconstruct the 6-expert routed feed-forward network (FFN) sum. At layers 20 and 32, we estimated ridge regression coefficients on fit splits and selected regularization strength on tune splits ($128 \to 5120$, 552B backbone frozen) to predict the exact top-6 routed FFN output sum $y \in \mathbb{R}^{5120}$ with zero extra weight reads at inference, comparing 96 compressed dimensions of resident shared-expert activations plus 32 common features (\texttt{Shared-Act}, A026) and 96 compressed dimensions from all 384 router logits plus 32 common features (\texttt{Router-384}, A021) against norm-only and swapped-shared controls. Reconstruction error is measured by the zero-predictor-normalized squared-norm residual ratio
\[
  R \;=\; \frac{\sum \|y - \hat{y}\|_2^2}{\sum \|y\|_2^2}
\]
($R = 1.0$ for the zero predictor; note that $R$ normalizes by uncentered squared norms rather than mean-centered variance). The pre-registered pass gate required $R \le 0.50$ and $\le 0.90\times$ the best control across both domains within the same layer. Across both layers and domains (512 held-out evaluation rows per cell, zero 13-gram overlap), Table~\ref{tab:a026} and Figure~\ref{fig:a012}a show that $R$ ranged from 0.8869 ($1 - R = 11.31\%$ on layer-20 Japanese \texttt{Router-384}) to 0.9662, exceeding the $0.50$ threshold in every cell. These measurements falsify the tested 128-dimensional linear surrogates, while leaving general uncompressed or nonlinear predictors unmeasured.

\begin{table}[htbp]
\centering
\caption{Zero-read 128-dimensional ridge reconstruction squared-norm residual ratio $R = \sum \|y - \hat{y}\|_2^2 / \sum \|y\|_2^2$ (lower is better; $R = 1.0$ corresponds to the zero predictor; pre-registered pass gate $R \le 0.50$ and $\le 0.90\times$ best control in both domains) for the 6-expert routed sum at layers 20 and 32 across 512 held-out rows per cell.}
\label{tab:a026}
\small
\begin{tabular}{rlrrrrl}
\toprule
Layer & Domain & Normed $R$ & Router-384 $R$ & Shared-Act $R$ & Swapped Shared $R$ & Verdict \\
\midrule
20 & Japanese & 0.9047 & 0.8869 & 0.9088 & 0.9330 & NO-GO \\
20 & Code & 0.9575 & 0.9504 & 0.9592 & 0.9819 & NO-GO \\
32 & Japanese & 0.9659 & 0.9605 & 0.9662 & 0.9735 & NO-GO \\
32 & Code & 0.9341 & 0.9280 & 0.9434 & 0.9517 & NO-GO \\
\bottomrule
\end{tabular}
\end{table}

\paragraph{Failure of Single-Layer Interaction Extraction and Step-Based Restoration Switching (IDEA-16 / A019).}
Multi-token compositional interactions and long-horizon state fidelity likewise resist single-layer or step-heuristic shortcuts. First, in a controlled 256-prompt two-condition interaction probe (IDEA-16), subtracting the exact second-order SwiGLU interaction of two frozen routed experts within a single layer shifted only 0.20--0.72\% of the target logit interaction gap, worsened the mean residual relative to no intervention, and produced a 0\% top-1 change---indicating that compositional logit interactions accumulate across depth rather than residing in an isolated MoE layer. Second, switching dynamically from local-window state restoration at early steps to compressed-history restoration at late generation steps (A019) degraded divergence at all 8 tested positions (compressed KL 2.059/2.388 vs.\ local-window KL 0.332/0.676), falsifying fixed step-switching rules.

\paragraph{Standalone Causal Circuit Pruning vs.\ Layer-36 State Injection (A032).}
Pruning the frozen 40-layer model to a sparse causal subgraph fails to beat equal-read baselines standalone, while highlighting the sensitivity of our code probe to late-layer upstream state. Extracting a frozen subset of layers, attention heads, and routed experts from assignment/negation fit prompts reduced measured CPU weight reads to 60.9\% (code) and 66.9\% (Japanese) of full 40-layer inference. On 12 unseen two-choice aliasing, overwrite, and negation pairs per domain---where the pre-registered gate required outperforming \emph{both} equal-read contiguous and equal-read random baselines---scores in \emph{pruned / contiguous / random} order were \textbf{7/12, 8/12, and 5/12} on Japanese (beating random, but trailing contiguous by 1 point) and \textbf{9/12, 10/12, and 10/12} on code (trailing both controls by 1 point). On this code two-choice probe, however, injecting the exact full-body layer-36 hidden state into the pruned circuit flipped accuracy from 9/12 to \textbf{12/12} under same-prompt injection and to \textbf{0/12} under swapped-prompt injection. While scoped strictly to this two-choice evaluation rather than proving layer-36 dominance over general reasoning, this contrast indicates that standalone sparse subgraphs extracted without retraining lose upstream state alignment required at late layers.

\FloatBarrier
\section{Geometry-Aware Approximations and Fast Causal Cores}
\label{sec:positive}

The falsifications in Section~\ref{sec:negative} rule out the tested zero-read linear predictors and unaligned standalone subgraphs, directing attention toward preserving long-range state alignment and nonlinear attention structure. In this section, we evaluate three constructive probes---selective long-range state restoration, a LogSumExp gradient-surface attention approximation, and a single-head strided 4-layer causal core---reporting both their positive signals and the exact pre-registered gates where rollout halts.

\paragraph{Selective Compressed Long-Range State Restoration.}
Preserving exact compressed long-range history while approximating only the short local window maintains high downstream fidelity on structured code. At a 1,025-token prefix followed by 128 evaluated tokens, full-layer state save/restore roundtrips passed 27/27 savepoints with exact 0\,bit-diff, and restoring exact compressed long-range state alongside an approximated local window achieved code full-vocabulary KL divergence of 0.0486 with 125/128 top-1 token agreement.

\begin{figure}[tbp]
\centering
\includegraphics[width=\textwidth]{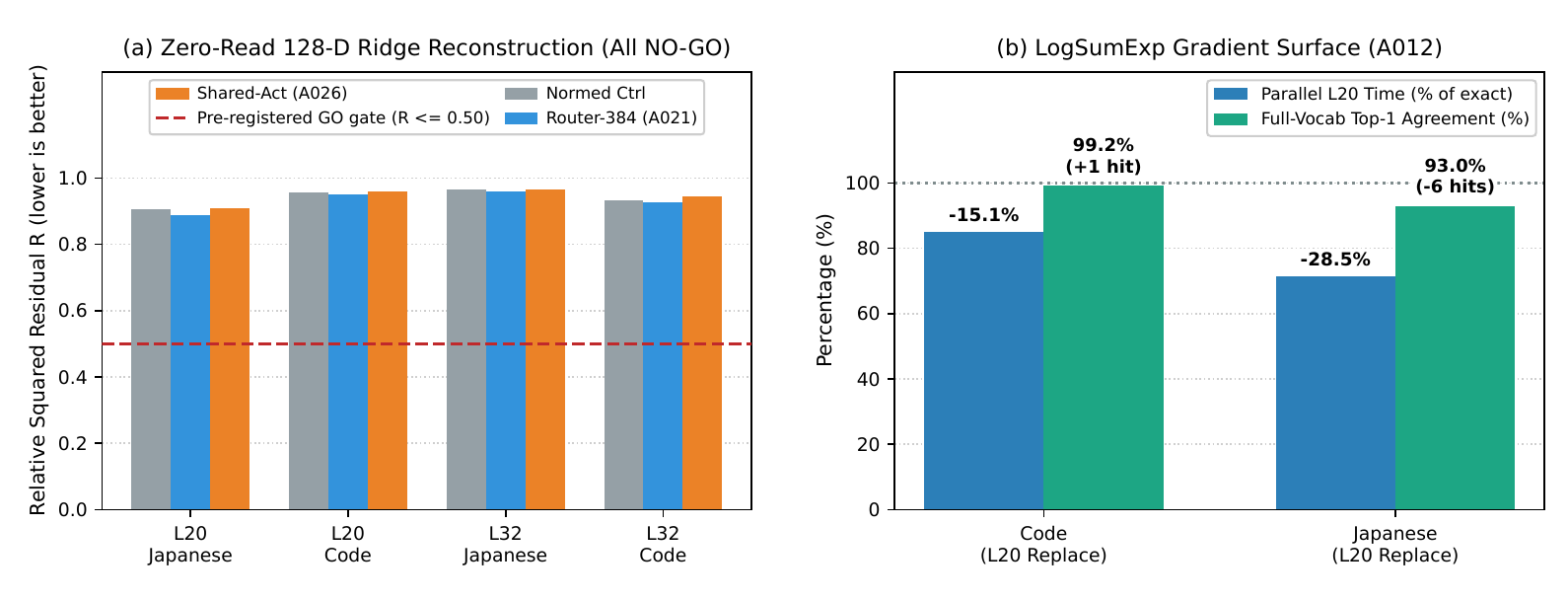}
\caption{Zero-read 128-dimensional ridge reconstruction vs.\ LogSumExp gradient-surface layer-20 replacement on the frozen 552B MoE. (a)~Zero-read 128-dimensional ridge probes fitted with the 552B backbone frozen from norms, compressed router logits (A021), or compressed shared-expert activations (A026) leave squared-norm residual ratios $R = 0.8869$--$0.9662$ across layers 20 and 32, failing the pre-registered $R \le 0.50$ gate in all cells. (b)~In full-body layer-20 replacement across 4 unseen documents (A012; $4 \times 128 = 512$ fixed positions, 256 per domain, plus $4 \times 64 = 256$ free-generated tokens), the LogSumExp gradient surface ($\sqrt{d}\nabla F$) reduces parallel layer-20 time by 15.1\% on code and 28.5\% on Japanese with fixed-sequence top-1 agreement of 99.22\% (254/256; +1 ground-truth hit) on code and 92.97\% (238/256; $-6$ hits) on Japanese (492/512 combined), while missing strict 100\% exact parity on both fixed positions (492/512) and free generation (141/256) under the provisional gate (\texttt{NO\_GO\_QUALITY\_COLLAPSE}: \texttt{DOWNSTREAM\_TOP1\_CHANGE} and \texttt{FREEGEN\_DIVERGENCE}).}
\label{fig:a012}
\end{figure}

\paragraph{LogSumExp Gradient Surface Attention Approximation and Body-Replacement Gate (A012).}
Formulating layer-20 attention via a LogSumExp gradient surface ($\sqrt{d}\nabla F$) passes isolated single-layer speed and within-head 512-component KL checks, reduces parallel layer-20 latency in full-body replacement, and halts at a provisional strict full-parity gate requiring 100\% exact matches on both fixed positions and free generation. In isolated single-layer ABBA benchmarks (including surface build, indexing, and exception fallback), the gradient surface achieved lower mean within-head KL than equal-capacity direct linear approximation while executing in 28.2\% of exact attention scan time on Japanese and 42.3\% on code (\texttt{GO\_BODY\_REPLACE}). When substituted into full-body 40-layer inference at layer~20 across 4 unseen documents ($4 \times 128 = 512$ fixed-sequence evaluation positions---256 on Japanese and 256 on code, totaling $512 \times 129{,}280 \times 4 = 264{,}765{,}440$ logit bytes---plus $4 \times 64 = 256$ free-generated tokens, 128 per domain), parallel layer-20 execution time under ABBA timing dropped by $-15.1\%$ on code ($591.2 \to 502.1\,\mu$s) and $-28.5\%$ on Japanese ($582.7 \to 416.6\,\mu$s), with lower mean full-vocabulary KL than direct linear approximation in both domains ($0.00567$ vs.\ $0.00652$ on code; $0.03722$ vs.\ $0.03845$ on Japanese; Figure~\ref{fig:a012}b). On fixed-sequence top-1 agreement against exact 552B logits across the 512 positions, the gradient surface matched \textbf{238 of 256} positions (\textbf{92.97\%}) in Japanese and \textbf{254 of 256} (\textbf{99.22\%}) in code, for \textbf{492 of 512} (\textbf{492/512}) overall; the direct linear method matched 239 of 256 positions in Japanese and 253 of 256 in code, also for 492 of 512 overall. On the separate ground-truth next-token accuracy metric, gradient-surface hits shifted from $237 \to 238$ (+1) in code and $190 \to 184$ ($-6$) in Japanese. In 64-token free generation ($4 \times 64 = 256$ tokens), both gradient and direct methods produced 0 short-period repetitions and 0 UTF-8 errors, and both methods matched \textbf{40 of 128 tokens in Japanese and 101 of 128 in code, for 141 of 256 (141/256) overall}, against unmodified 552B free generation. Because the provisional body-replacement gate required 100\% exact parity on \emph{both} the 512 fixed positions and the 256 free-generated tokens, missing full parity on both triggered \texttt{NO\_GO\_QUALITY\_COLLAPSE} with logged reasons \texttt{DOWNSTREAM\_TOP1\_CHANGE} and \texttt{FREEGEN\_DIVERGENCE} (denoting failure of the strict exact-match gate rather than evaluated semantic collapse), pausing multi-layer rollout.

\paragraph{4-Layer Causal Core with Single-Head Strided Routing (Plan B-1H).}
In a compact GPU-resident causal core, re-indexing a single attention head achieves 1,024-token sensitivity beyond the local window with zero extra parameters. Modifying only head~4 of layer~4 in a 53.3M-parameter 4-layer causal model (128-token local window, 509-token native receptive field) to attend at a 128-token stride into the past broke the 509-token receptive barrier: across 16 unseen-style 1,025-token prompt pairs differing by a single token flip at position~0, the local-window baseline produced exact 0\,bit-diff at the final position (1,024 tokens downstream) on 16/16 pairs, whereas the single-head strided variant propagated nonzero hidden-state and output-logit differences across the full 1,024-token span on all 16/16 pairs (backpropagated gradient norm 0.03224). On Tesla P40 outer-clock ABBA benchmarks, steady-state decode p95 latency was \textbf{0.9625\,ms/token} (+0.25\% overhead relative to local baseline, sustaining a 1-second rolling-window p05 of \textbf{1,043\,tok/s}) with 0 CUDA \texttt{memcheck} and \texttt{synccheck} errors.
In a subsequent 130-update (1.04M-token) single-L4 training smoke comparison, both the local baseline and the strided 1H variant remained underfit on zero-shot two-choice retrieval (0/32 exact hits). Parameter inspection noted one candidate bottleneck---under the 129,280-token vocabulary, 84\% of trainable parameters resided in the output vocabulary head---an observation that motivated exploring compact shared representations, two-layer looped re-reading, and hierarchical key-value (KV) compression in Paper~2~\citep{singul2refractloop2026}.

\FloatBarrier
\section{Related Work and Position in the Singul Series}
\label{sec:related}

The system profiles and mechanism probes in Sections~\ref{sec:bandwidth}--\ref{sec:positive} clarify where single-stream MoE serving diverges from batched or retraining-heavy regimes studied in prior literature, and define the empirical starting point for subsequent papers in the Singul series.

\paragraph{Comparison with Prior MoE and Long-Context Acceleration.}
Recent work mitigates MoE and sequential latency through cross-layer FFN fusion~\citep{ffnfusion2025}, learned dynamic layer routing~\citep{drllm2025}, expert-budgeted speculative decoding~\citep{moespec2026}, windowed mean-throughput adaptation (SPIRIT), or trained low-rank expert surrogates (SPICE), while hierarchical autoregressive chunking~\citep{photon2025} and layer-shared recursive Transformers~\citep{rrt2024} compress long-context memory or parameter counts. Our measurements complement these studies by isolating strict batch-1 p05 behavior on an unmodified 552B MoE without retraining. Specifically, whereas expert budgeting helps bound speculative verification traffic~\citep{moespec2026}, our W8 oracle profile (16.49 and 16.04\,tok/s at 7.225 and 13.275\,GB/step mean node-1 IMC reads) shows that exact 552B verification alone stays far below 100\,tok/s on commodity DDR4 hardware; and whereas trained surrogates invest substantial backbone or adapter compute, our A026/A021 and A032 probes document the concrete limits of 128-dimensional ridge probes fitted with the 552B backbone frozen ($R = 0.8869$--$0.9662$) and unaligned standalone sparse circuits.

\paragraph{Motivation for Subsequent Singul Architectures.}
Two empirical observations from this first report motivated our follow-up investigations:
\begin{enumerate}
  \item \textbf{Write-Decoupled Hierarchical Recursion (Paper~2, RefractLoop~\citep{singul2refractloop2026}):} The Plan~B-1H probe in Section~\ref{sec:positive} demonstrated sub-millisecond P40 execution (0.9625\,ms/token) and 1,024-token strided sensitivity in a 4-layer core, while highlighting the 84\% trainable-parameter concentration in a 129,280-token vocabulary head during our 130-update smoke run. Those observations motivated investigating compact tied BPE representations paired with write-decoupled causal dynamic chunking and two-step recursive reading in RefractLoop.
  \item \textbf{Variational Zero-Distortion Skipping and Relational Delegation (Paper~3, Staton~\citep{singul3staton2026}):} While the LogSumExp gradient surface (A012) cut parallel layer-20 time by 15.1--28.5\% with 99.22\% (254/256) code and 92.97\% (238/256) Japanese fixed-sequence top-1 agreement across 512 positions, its $-6$-hit shift on Japanese and its halt at the strict full-parity gate across both fixed positions (492/512) and free generation (141/256) illustrated the difficulty of skipping work with soft approximations that never reach exact algebraic zero. That tension motivated formulating exact zero-distortion Cauchy--Schwarz parent-ball block skipping, box-constrained piecewise-quadratic Schur delegation, and local-effort shift detection from a shared free-energy functional in Staton.
\end{enumerate}

\section{Conclusion}
\label{sec:conclusion}

Profiling a frozen 552B sparse MoE under single-conversation, batch-1 p05 guarantees and explicit bit-exactness gates separates actionable systems optimizations from ineffective zero-read shortcuts. Once external-table I/O is compressed to 0.685\,ms/token via batched TCP (lifting p05 decode to 11.49\,tok/s), exact batch-1 serving and even 100\%-accepted 8-token oracle verification remain bounded by host memory traffic (16.49 and 16.04\,tok/s at 7.225 and 13.275\,GB/step mean node-1 IMC reads), while 64/128-token chunked catch-up isolates NUMA page placement and per-expert weight-panel reuse---alongside avoiding BF16 gate-fusion contention---as the primary exact-engine bottlenecks. Across mechanism probes, 128-dimensional zero-read ridge probes fitted with the 552B backbone frozen from shared activations or compressed router logits fail ($R = 0.8869$--$0.9662 > 0.50$), and standalone pruned subgraphs miss the stronger equal-read baseline by 1 point in both domains (7/12 vs.\ 8/12 contiguous and 5/12 random on Japanese; 9/12 vs.\ 10/12 on code) while flipping to 12/12 vs.\ 0/12 on the code two-choice probe under layer-36 state injection. Finally, preserving compressed long-range state (code KL 0.0486), applying a LogSumExp gradient surface at layer~20 ($-15.1\%$ to $-28.5\%$ parallel layer-20 time, bounded by 492/512 fixed-sequence and 141/256 free-generation exact-match parity under \texttt{NO\_GO\_QUALITY\_COLLAPSE}), and striding a single head across 1,024 tokens in a sub-millisecond 4-layer causal core (0.9625\,ms/token, p05 1,043\,tok/s) establish reproducible empirical baselines for memory-constrained inference.

\section*{Reproducibility and Open Artifacts}
All public research notes, raw benchmark logs, and deterministic replay verification scripts are available at \url{https://github.com/i-Qbu/singul}. Every negative result and pre-registered gate failure is published alongside positive findings.

\bibliographystyle{plainnat}
\bibliography{refs}
\end{document}